\documentclass[conference]{IEEEtran}
\IEEEoverridecommandlockouts

\usepackage{cite}
\usepackage{amsmath,amssymb,amsfonts}
\usepackage{algorithmic}
\usepackage{graphicx}
\usepackage{textcomp}
\usepackage{url}
\usepackage{xcolor}
\def\BibTeX{{\rm B\kern-.05em{\sc i\kern-.025em b}\kern-.08em
    T\kern-.1667em\lower.7ex\hbox{E}\kern-.125emX}}
\begin{document}

\title{Zero-Shot and Few-Shot Detection of Parkinson's Disease from Hand-Drawn Wave and Spiral Patterns Using CLIP}

\author{
\IEEEauthorblockN{Md. Ismiel Hossen Abir}
Researcher \\
\IEEEauthorblockA{\textit{Athena SynCognition Lab} \\
Dhaka, Bangladesh\\
ismielabir286@gmail.com}
\and
\IEEEauthorblockN{Nayeema Ferdous}
Dept. of Computer Science \& Engineering \\
\IEEEauthorblockA{\textit{Jahangirnagar University} \\
Dhaka, Bangladesh \\
nayeemaferdous987@gmail.com}
\and
\IEEEauthorblockN{AKM Bahalul Haque}
Faculty of Science \& Engineering\\
\IEEEauthorblockA{\textit{Abo Akademi University} \\
Turku, Finland \\
akmbahalul.haque@abo.fi}
\and
\IEEEauthorblockN{Mohamad Al Saeed}
Tun Razak Graduate School \\
\IEEEauthorblockA{\textit{Universiti Tun Abdul Razak (UNIRAZAK)} \\
Kuala Lumpur, Malaysia \\
m.alsaid007@gmail.com}
\and
\IEEEauthorblockN{Chong Peng Lean}
Tun Razak Graduate School \\
\IEEEauthorblockA{\textit{Universiti Tun Abdul Razak (UNIRAZAK)} \\
Kuala Lumpur, Malaysia \\
keith@unirazak.edu.my}
}

\maketitle

\begin{abstract}
Parkinson's disease (PD) is a progressive neurodegenerative disorder that presents significant diagnostic challenges. Hand-drawn spiral and wave patterns can provide useful information about motor problems related to PD. However, many existing automated methods require large labeled datasets for training. This study explores the use of the Contrastive Language-Image Pre-training (CLIP) model for zero-shot and few-shot PD detection using hand-drawn wave and spiral patterns. For zero-shot classification, we used three prompt strategies: Visual Description, Clinical Assessment, and Expert Neurologist. We also evaluated a few-shot setting using 1, 3, 5, 10, and 15 reference images per class. The zero-shot model achieved 74\% accuracy on wave drawings with Visual Description prompts and 67\% on spiral drawings with Clinical Assessment prompts. Few-shot learning improved the results, with the 10-shot setting achieving the best accuracy of 73\% for wave drawings and 79\% for spiral drawings. The few-shot models also showed better F1-score, specificity, and AUC-ROC than the zero-shot models. Overall, this approach is useful in low-resource settings where collecting large labeled datasets is difficult. 
\end{abstract}


\section{Introduction}
Parkinson's disease (PD) is a progressive, neurodegenerative disease in which the motor system is primarily affected, resulting in symptoms like resting tremor, rigidity, and postural instability. Although neurological advances have made significant strides in recent decades, the diagnosis of PD remains largely clinical and subjective, with no definitive biochemical or imaging test to confirm it at an early stage \cite{huang2024early}. This diagnostic uncertainty is especially troublesome in the early stages of the disease, when early intervention might have a major impact on slowing motor decline, thus making it essential to have low-cost, easily administered, objective screening tools \cite{saadh2025comprehensive}.

Hand-drawn spiral and wave patterns have proven to be an interesting modality for behavioral screening of PD. Fine-coordinated motor control is required for spiral drawing, making it highly susceptible to tremor and the movement irregularities typical of PD; it has been suggested that it could be a useful non-invasive alternative to standard motor measures, such as the UPDRS. Spiral/wave drawing tests have proven sensitive and specific in discriminating PD patients from healthy controls, both paper-based and digitized, and this has been done repeatedly, even in the early stages of PD. This has led to a significant amount of research using classical machine learning and deep convolutional neural networks (CNNs) to automate PD detection from the drawings \cite{razaq2025deep}. More recent studies have applied multistage CNN classifiers to ensemble spiral and wave sketches and extended this to the dynamics of finger-drawing on a smartphone using hybrid 1D-CNN and BiGRU architectures that jointly model temporal and spatial drawing features, resulting in an accuracy of more than 91\% for the combined task. Other works have used feature-selection pipelines (PCA, RFE, LASSO, ANOVA) in combination with classifiers such as SVM, RF, and XGBoost to achieve more robust performance on spiral-drawing datasets \cite{al2025hybrid}.

Despite these advances, existing PD-detection systems share a common limitation: they are fully supervised and dataset-specific, requiring large volumes of labeled spiral/wave drawings for training before they generalize to new populations, drawing devices, or acquisition protocols \cite{chen2025neural}. Given that PD drawing datasets are typically small, imbalanced, and collected under heterogeneous conditions, this reliance on extensive labeled data constrains the scalability and clinical transferability of prior approaches \cite{shastry2025deep}.

Foundation models have recently made an impact on computer vision by learning from large-scale image–text corpora. In particular, the Contrastive Language–Image Pretraining (CLIP) model has shown outstanding transferability across unseen visual recognition tasks through contrastive vision–language learning. Unlike traditional supervised models, CLIP connects semantic information in natural language to visual representations, allowing for strong zero-shot inference and efficient adaptation with just a few labeled examples. CLIP was trained on ~400 million internet-mined image–text pairs by Radford et al. \cite{radford2021learning} with a contrastive learning objective. The model comprises two separate encoders: an image encoder to obtain image representations and a text encoder to produce semantic embeddings from natural language descriptions. CLIP is trained to maximize the similarity between pairs of matching image–text while minimizing the similarity between pairs of unrelated image–text. Both the images and the text are thus embedded in a common space, and semantic similarity can be exploited for image recognition without task-specific retraining. Hence, zero-shot and few-shot learning have emerged as potential paradigms for medical image analysis, especially for tasks where annotated data is limited. To fill that void, this study focuses on the CLIP model for detecting PD from hand-drawn wave and spiral patterns in zero-shot and few-shot settings. In particular, it investigates \\
(i) The ability of CLIP's pre-trained image-text embeddings, when aligned with natural language class prompts, to distinguish between PD drawings and healthy drawings. \\
(ii) The study systematically designs and compares multiple prompt strategies (Visual Description, Clinical Assessment, and Expert Neurologist) to effectively align visual features with clinical concepts for zero-shot classification.\\
With this aim, this work proposes a data-efficient, potentially more generalizable alternative to fully supervised PD-drawing classifiers and broadens the limited literature on leveraging vision-language foundation models for neurological disease screening using motor biomarkers.

\begin{figure*}[!htb]
\centerline{\includegraphics[width=1\linewidth]{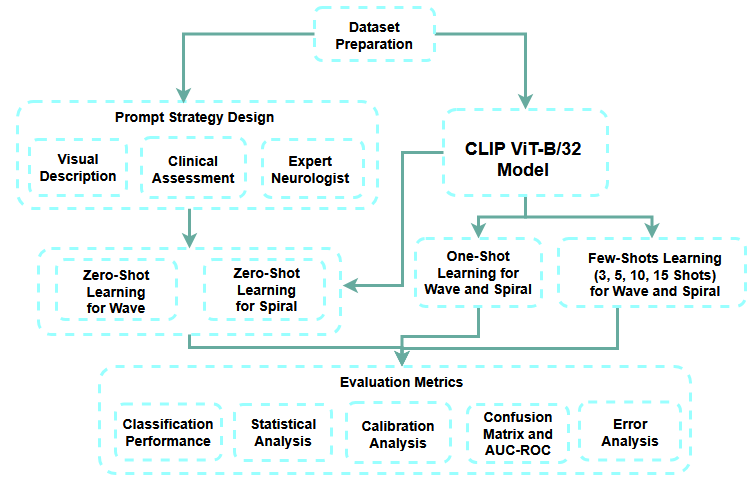}}
\caption{Workflow Diagram}
\label{workflow}
\end{figure*}

\section{Literature Review}

\subsection{Parkinson's Disease and Handwriting-Based Diagnosis}
Recent epidemiological studies indicate that PD is the second most common neurodegenerative disorder after Alzheimer's disease, and it affects over 10 million people worldwide, and with population aging, would be expected to rise significantly \cite{dorsey2018global}. It is one of the biggest challenges in clinical diagnosis, as the motor symptoms may be clinically evident only after a significant proportion of dopaminergic neurons have degenerated (around 50–70\%)\cite{horsager2024brain}. Researchers have focused on developing digital biomarkers that can objectively quantify fine motor abnormalities characteristic of PD. Janssen et al. \cite{janssen2024digital} constructed deep learning models using spiral and wave datasets and reported excellent classification results with automatic feature extraction. Similarly, Farhah et al. \cite{farhah2024utilizing} used EfficientNetV2-S for handwriting classification, achieving high diagnostic accuracy and demonstrating the efficiency of contemporary convolutional architectures in identifying handwriting patterns in Parkinsonian patients. Handwriting diagnosis has been a promising technique, but there are a number of limitations. Current approaches rely on large annotated datasets, extensive supervised learning, and carefully engineered network architectures. Bensefia et al. \cite{bensefia2026handwriting} mentioned that medical handwriting datasets are typically small in size owing to the need for neurologists and a standardized procedure for sampling and ethical approval. As a result, most supervised models are not generalizable across the population and acquisition devices.

\subsection{AI and Deep Learning for Parkinson's Disease Detection}
Artificial Intelligence (AI) is one of the most exciting technologies to date for early diagnosis of Parkinson's disease (PD) as it provides automated and objective analysis of complex clinical data. In contrast to traditional diagnostic methods, which mainly rely on neurological examination and clinical judgment. Jingcheng et al. \cite{lu2026multimodal} combined clinical assessment, acoustic feature analysis of the voice, and genetic variant data to create a multi-modal prediction model. Clinical and voice data were used to train Random Forest, XGBoost, and LightGBM models, and genetic variants were used to train a separate classifier to identify the subtype. Choi et al. \cite{choi2026digital} suggest a two-step explainable AI framework that leverages vertical ground reaction force (VGRF) signals to detect PDs reliably and estimate the severity over time. As observed in the one-dimensional network, it performed better than other networks, and the random forest classifier showed better performance than other machine learning techniques, as indicated by Fouladi et al. \cite{fouladi2026advanced}. Similar to Bakry et al. \cite{bakry2026automated}, extreme gradient boosting (XGB or XGBoost), artificial neural networks (ANN), Naive Bayes (NB), K-nearest neighbor (KNN), multilayer perceptron (MLP), logistic regression (LR), support vector machine (SVM), and ridge classifier with cross-validation (RidgeCV) were among the AI models.

\subsection{Vision–Language Models, CLIP, Zero-Shot and Few-Shot Learning}
CLIP-based frameworks have been used successfully for disease classification, medical image retrieval, report generation, segmentation, and multi-modal clinical reasoning. Wang et al. \cite{wang2022medclip} mention that MedCLIP makes use of medical semantic supervision by learning from unpaired medical pictures and medical stories to perform a more effective image–text alignment than the unique CLIP model. Likewise, Zhang et al. \cite{zhang2023biomedclip} developed BiomedCLIP, which was trained solely on biomedical image–text pairs, enabling it to learn biomedical domain-specific semantic knowledge to further enhance zero-shot and few-shot performance across various biomedical imaging tasks. These specialized models are also consistently superior to general-purpose CLIP in applications such as healthcare, where the representations better capture clinical concepts and terminology. It has been demonstrated by Woerner et al. \cite{woerner2024navigating} that CLIP few-shot adaptation can boost classification accuracy without a lot of annotation labor, compared to zero-shot inference. This capability is especially useful for medical applications, where expert annotations can be hard to come by and expensive. On the one hand, Xu et al. \cite{zhang2024mediclip} use MediCLIP for few-shot anomaly detection by adapting and synthesizing anomalies using self-supervision; on the other hand, Shiri et al. \cite{shiri2025madclip} use MadCLIP for few-shot medical image classification and segmentation with pretrained vision–language representations. These methods have shown that CLIP-based models can outperform state-of-the-art competitors even with a few labeled data points.

\section{Methodology}
In this section, we will describe the data analysis, CLIP model, prompt strategy design, zero-shot and few-shot learning, and then evaluation metrics with an experimental setup. Figure \ref{workflow} illustrates the workflow diagram of this study.

\subsection{Dataset Preprocessing}
\begin{figure}[!htb]
\centerline{\includegraphics[width=\linewidth]{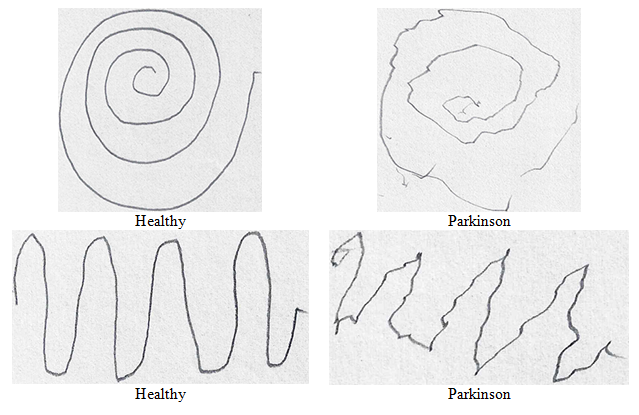}}
\caption{Sample Dataset Visualization}
\label{sample_img}
\end{figure}

In this study, we used Parkinson’s wave and spiral drawing datasets \cite{mader2018parkinsonsdrawings, Zham2017-vw}. These datasets contain hand-drawn waves and spirals from two groups: healthy and Parkinson's \cite{mader2018parkinsonsdrawings,Zham2017-vw}. For both wave and spiral datasets, the training set contains a total of 72 images (36 healthy and 36 Parkinson’s), and the testing set contains 30 images (15 healthy and 15 Parkinson’s) \cite{mader2018parkinsonsdrawings, Zham2017-vw}. Figure \ref{sample_img} shows sample images from both the wave and spiral datasets. In the data preprocessing step, we converted all images to RGB and increased their contrast by 1.5. This contrast enhancement mainly helps make the drawing features more visible.

\subsection{CLIP Model}
In this study, we used the CLIP (Contrastive Language-Image Pre-training) model for both zero-shot and few-shot experiments \cite{Radford2021-ck}. The CLIP model is a powerful multimodal model that learns to connect both images and text \cite{Radford2021-ck}. The CLIP model mainly uses two components: an image encoder and a text encoder \cite{Radford2021-ck}. For this study, we used the CLIP ViT-B/32 model, which uses the Vision Transformer architecture with a 32x32 patch size. This model was selected for several key reasons, including its zero-shot classification capabilities and its ability to understand both visual and textual descriptions. The model was loaded with pre-trained weights and kept frozen during evaluation. Here, we do not include any additional training or fine-tuning. This approach helps us evaluate the model’s ability to distinguish between healthy and Parkinson’s drawings. For zero-shot learning, we used both the model's image and text encoders.  For few-shot learning, we utilized only the image encoder component of the same CLIP model. Reference images were used in each of the few-shot learning experiments. 

\begin{table*}[!htb]
\centering
\caption{Prompt strategies for zero-shot classification}
\label{tab:prompts}
\begin{tabular}{p{1.5cm} p{5.5cm}  p{6cm}}
\hline
\textbf{Strategy} & \textbf{Healthy Prompt} & \textbf{Parkinson's Prompt} \\
\hline
Visual Description (Wave) & a smooth, regular, hand-drawn wave with steady lines and consistent shape. a normal wave drawing with stable hand movement and even curves & a shaky, irregular hand-drawn wave with unstable lines and uneven shape.  a wave drawing with tremor and unstable hand movement, causing distorted curves \\
\hline
Visual Description (Spiral) & a smooth, regular Archimedes spiral drawing with steady hand movement and evenly spaced, clean circular loops & a shaky, irregular Archimedes spiral drawing with tremor causing uneven loops, distorted circles, and unstable hand movement \\
\hline
Clinical Assessment (Wave) & Archimedes spiral drawing test from a neurological examination showing normal motor function with smooth, continuous spiral and consistent spacing & Archimedes spiral drawing test from a neurological examination showing impaired motor function with tremor, irregular spiral shape, and uneven spacing \\
\hline
Clinical Assessment (Spiral) & Archimedes spiral drawing with clean, continuous circular loops, uniform spacing, and smooth, stable hand movement & Archimedes spiral drawing with broken, irregular loops, uneven spacing, tremor-induced distortions, and unstable, shaky hand movement \\
\hline
Expert Neurologist (Wave) & board-certified neurologist assessment of this spiral wave indicates healthy motor coordination & board-certified neurologist assessment of this spiral wave indicates Parkinsonian motor dysfunction \\
\hline
Expert Neurologist (Spiral) & board-certified neurologist assessment of this Archimedes spiral indicates healthy motor coordination & board-certified neurologist assessment of this Archimedes spiral indicates Parkinsonian motor dysfunction \\
\hline
\end{tabular}
\end{table*}

\subsection{Prompt Strategy Design for Zero-Shot Learning}
In zero-shot learning, we used three different prompt strategies for both spiral and wave drawing: visual description, clinical assessment, and an expert neurologist. In the visual description part, it describes simple visual features, such as smoothness, regularity, shakiness, and irregularity, for healthy and Parkinson's classes. For the clinical assessment part, it describes the drawings using simple clinical terms related to motor function and tremor. For the expert neurologist part, we used a prompt that describes the drawings as assessed by a neurologist, focusing on healthy motor coordination or Parkinsonian motor dysfunction. Table \ref{tab:prompts} shows all three prompt strategies for both wave and spiral datasets. These strategies were designed to identify the most effective type of description for distinguishing healthy from Parkinson's drawings.

\subsection{One-Shot and Few-Shot Learning}
One-shot and few-shot learning enable the CLIP model to classify images with a small number of labeled examples per class. In this study, we used 1, 3, 5, 10, and 15 reference images per class for both healthy and Parkinson's drawings. The reference images were randomly selected, and those specific reference images were removed from the test images to prevent data leakage. For all the few-shot and one-shot learning, we used the CLIP image encoder. For testing purposes, we included all the available images except the reference images.

\subsection{Evaluation Metrics and Experimental Setup}
We evaluated the study using several metrics, including accuracy, precision, recall, F1-score, sensitivity, specificity, PPV, NPV, AUC-ROC, Cohen’s kappa, and MCC. We also assess prediction reliability using the Expected Calibration Error (ECE) and the Brier score. For the statistical analysis, we include z-score, p-value, and 95\% confidence interval. Here, TP, TN, FP, and FN represent true positive, true negative, false positive, and false negative, respectively. The following equations were used to calculate the metrics. 

\begin{equation}
\text{Accuracy} = \frac{TP + TN}{TP + TN + FP + FN}
\end{equation}

\begin{equation}
\text{Precision} = \frac{TP}{TP + FP}
\end{equation}

\begin{equation}
\text{Recall} = \frac{TP}{TP + FN}
\end{equation}

\begin{equation}
\text{F1} = 2 \times \frac{\text{Precision} \times \text{Recall}}{\text{Precision} + \text{Recall}}
\end{equation}

\begin{equation}
\text{Specificity} = \frac{TN}{TN + FP}
\end{equation}

\begin{equation}
\text{NPV} = \frac{TN}{TN + FN}
\end{equation}

All experiments were implemented using PyTorch and the Hugging Face Transformers library with the pre-trained CLIP ViT-B/32 model. The experimental environment was a Kaggle notebook.  

\section{Experimental Results}

\subsection{Zero-Shot Wave and Spiral Drawing}
Table \ref{tab:zs_wave}, the results of the zero-shot classification of wave drawings based on the CLIP model are shown. The Visual Description prompting strategy achieved the best performance with an accuracy of 74\%, an F1-score of 0.74, and an AUC-ROC of 0.82. 

\begin{table}[!htb]
\caption{Zero-shot wave drawing classification performance}
\label{tab:zs_wave}
\centering
\begin{tabular}{p{1.5cm} p{1cm}  p{1cm} p{1cm}  p{1cm} p{1cm}}
\hline
Strategy & Accuracy & F1-score & Sensitivity & Specificity & AUC-ROC \\
\hline
Visual Description  & 0.74 & 0.74 & 0.75 & 0.72 & 0.82 \\
\hline
Clinical \newline Assessment & 0.74 & 0.73 & 0.56 & 0.92 & 0.83 \\
\hline
Expert \newline Neurologist  & 0.72 & 0.72 & 0.78 & 0.67 & 0.77 \\
\hline
\end{tabular}
\end{table}

To evaluate the ability of the CLIP model to classify hand-drawn spiral patterns, the classification results are shown in Table \ref{tab:zs_spiral}. The Clinical Assessment prompt had an overall accuracy of 67\%, F1-score of 0.66, and AUC-ROC score of 0.77 among the evaluated prompting strategies.  

\begin{table}[!htb]
\caption{Zero-shot spiral drawing classification performance}
\label{tab:zs_spiral}
\centering
\begin{tabular}{p{1.5cm} p{1cm}  p{1cm} p{1cm}  p{1cm} p{1cm}}
\hline
Strategy & Accuracy & F1-score & Sensitivity & Specificity & AUC-ROC \\
\hline
Visual Description  & 0.58 & 0.56 & 0.81 & 0.36 & 0.65 \\
\hline
Clinical \newline Assessment & 0.67 & 0.66 & 0.56 & 0.78 & 0.77 \\
\hline
Expert \newline Neurologist  & 0.64 & 0.61 & 0.39 & 0.89 & 0.75 \\
\hline
\end{tabular}
\end{table}

\subsection{Few-Shot Wave Drawing}
The few-shot classification results of the CLIP model are shown in Figure 5 and Table \ref{tab:fs_wave} for hand-drawn wave patterns. The 10-shot configuration had the best overall performance with accuracy (73\%), F1-score (0.73), specificity (0.85) and AUC-ROC (0.79). The model has been evaluated using the confusion matrix and correctly classifies 35 healthy and 25 Parkinson's samples, with 16 Parkinson's and 6 healthy samples misclassified.

\begin{table}[!htb]
\caption{Few-shot wave drawing classification performance}
\label{tab:fs_wave}
\centering
\begin{tabular}{p{1cm} p{1cm}  p{1cm} p{1cm}  p{1cm} p{0.5cm}}
\hline
Config & Accuracy & F1-score & Sensitivity & Specificity & AUC-ROC \\
\hline
1-shot  & 0.61 & 0.57 & 0.92 & 0.30 & 0.67 \\
\hline
3-shot  & 0.67 & 0.67 & 0.63 & 0.71 & 0.75 \\
\hline
5-shot  & 0.66 & 0.66 & 0.54 & 0.78 & 0.79 \\
\hline
10-shot & 0.73 & 0.73 & 0.61 & 0.85 & 0.79 \\
\hline
15-shot & 0.69 & 0.69 & 0.64 & 0.75 & 0.75 \\
\hline
\end{tabular}
\end{table}

\begin{figure}[!htb]
\centerline{\includegraphics[width=\linewidth]{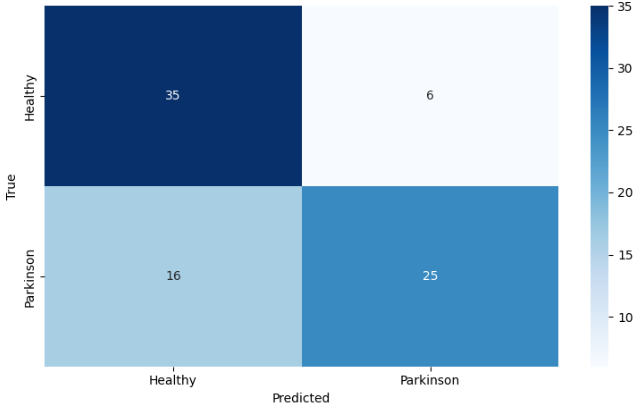}}
\caption{10 Shot Wave}
\label{sample}
\end{figure}

\subsection{Few-Shot Spiral Drawing}
The few-shot classification performance of the CLIP model on hand-drawn spiral patterns is shown in both Figure 6 and Table \ref{tab:fs_spiral}. The configuration with 10 shots had the best classification accuracy (79\%), F1 score (0.79), specificity (0.88) and AUC-ROC score (0.86) among the evaluated configurations. The confusion matrix indicates that the model correctly classified 36 healthy and 29 Parkinson's samples, with 5 healthy and 12 Parkinson's samples misclassified.

\begin{table}[!htb]
\caption{Few-shot spiral drawing classification performance}
\label{tab:fs_spiral}
\centering
\begin{tabular}{p{1cm} p{1cm}  p{1cm} p{1cm}  p{1cm} p{0.5cm}}
\hline
Config & Accuracy & F1-score & Sensitivity & Specificity & AUC-ROC \\
\hline
1-shot  & 0.65 & 0.60 & 0.30 & 1.00 & 0.77 \\
3-shot  & 0.68 & 0.68 & 0.75 & 0.60 & 0.74 \\
5-shot  & 0.72 & 0.72 & 0.78 & 0.65 & 0.81 \\
10-shot & 0.79 & 0.79 & 0.71 & 0.88 & 0.86 \\
15-shot & 0.78 & 0.78 & 0.75 & 0.81 & 0.90 \\
\hline
\end{tabular}
\end{table}

\begin{figure}[!htb]
\centerline{\includegraphics[width=\linewidth]{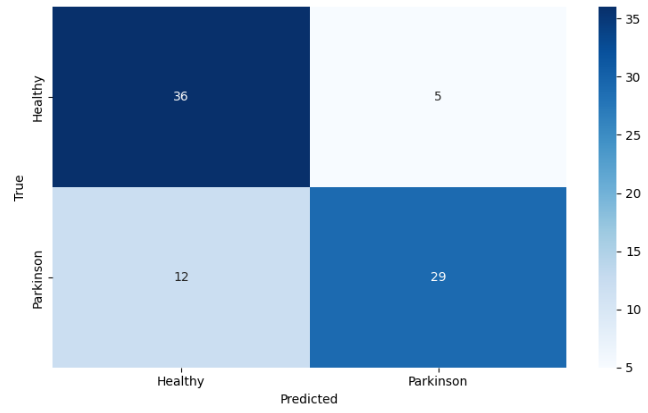}}
\caption{10 Shot Spiral}
\label{sample1}
\end{figure}

\subsection{Statistic, Calibration, and Error Analysis}

Table \ref{tab:clinical_all} provides a complete comparison of the other metrics used for evaluating the zero-shot and few-shot CLIP classification with wave and spiral drawings. The Clinical Assessment prompt had the highest positive predictive value (PPV = 0.87) for wave classification, while the Expert Neurologist prompt had the highest PPV (0.78). The agreement results (Cohen's Kappa and Matthews Correlation Coefficient (MCC)) were relatively low across all zero-shot settings. Conversely, the few-shot models continually produced better predictive results. Of particular note is the 10-shot spiral, which showed the largest PPV (0.85), Kappa (0.59), and MCC (0.59), indicating better agreement between predicted and true labels and a more balanced classification performance. Furthermore, better probability calibration and greater prediction reliability are evidenced by the lower ECE and Brier scores achieved by the few-shot configurations.

\begin{table}[!htb]
\caption{Performance Metrics Comparison}
\label{tab:clinical_all}
\centering
{%
\begin{tabular}{lcccccc}
\hline
Configuration & PPV & NPV & Kappa & MCC & ECE & Brier \\
\hline
\multicolumn{7}{c}{Zero-Shot Wave} \\
\hline
Visual Description   & 0.73 & 0.74 & 0.47 & 0.47 & 0.26 & 0.25 \\
Clinical Assessment  & 0.87 & 0.67 & 0.47 & 0.51 & 0.25 & 0.25 \\
Expert Neurologist   & 0.70 & 0.75 & 0.44 & 0.45 & 0.23 & 0.24 \\
\hline
\multicolumn{7}{c}{Zero-Shot Spiral} \\
\hline
Visual Description   & 0.56 & 0.65 & 0.17 & 0.19 & 0.33 & 0.35 \\
Clinical Assessment  & 0.71 & 0.64 & 0.33 & 0.34 & 0.28 & 0.28 \\
Expert Neurologist   & 0.78 & 0.59 & 0.28 & 0.32 & 0.32 & 0.30 \\
\hline
\multicolumn{7}{c}{Few-Shot Wave} \\
\hline
1-shot   & 0.57 & 0.79 & 0.22 & 0.28 & 0.10 & 0.25 \\
3-shot   & 0.68 & 0.65 & 0.33 & 0.33 & 0.16 & 0.25 \\
5-shot   & 0.71 & 0.63 & 0.33 & 0.34 & 0.16 & 0.25 \\
10-shot  & 0.81 & 0.69 & 0.46 & 0.48 & 0.23 & 0.25 \\
15-shot  & 0.72 & 0.68 & 0.39 & 0.39 & 0.19 & 0.25 \\
\hline
\multicolumn{7}{c}{Few-Shot Spiral} \\
\hline
1-shot   & 1.00 & 0.59 & 0.30 & 0.42 & 0.14 & 0.25 \\
3-shot   & 0.65 & 0.71 & 0.35 & 0.36 & 0.18 & 0.25 \\
5-shot   & 0.69 & 0.75 & 0.43 & 0.44 & 0.22 & 0.25 \\
10-shot  & 0.85 & 0.75 & 0.59 & 0.59 & 0.29 & 0.25 \\
15-shot  & 0.79 & 0.76 & 0.56 & 0.56 & 0.28 & 0.25 \\
\hline
\end{tabular}%
}
\end{table}

The results of the statistical significance analysis of the few-shot settings were statistically significant (p < 0.01), with the 10-shot spiral setting providing the highest accuracy (79\%, 95\% CI: 0.68–0.88, p < 0.000001). Only the Clinical Assessment strategy was statistically significant in the zero-shot spiral setting, while all zero-shot wave strategies were significant. These results strongly support the statistical evidence for the proposed few-shot CLIP framework in improving performance on Parkinson's disease detection compared to the zero-shot learning benchmark.

\section{Discussion}
The zero-shot results showed that CLIP can distinguish between healthy and Parkinson’s drawings using only text prompts. For spiral drawings, the clinical assessment prompt strategy showed the best 67\% accuracy, but visual description showed the lowest 58\% accuracy score. On the other hand, the visual description prompt strategy performed best for wave drawings, with 74\% accuracy, while other prompt strategies showed similar scores. This shows that different prompt strategies can affect model performance. 
The few-shot technique achieves higher accuracy as the number of reference images increases. The 10-shot setting achieved the best score for both wave (73\%) and spiral (79\%) drawings. For the wave drawing, zero-shot shows the highest accuracy, 74\% in both visual description and clinical assessment prompt strategies. For few-shot learning, it shows the highest score in the 10-shot, which is 73\%. However, in the spiral drawing, zero-shot learning achieved the highest accuracy of 67\%, whereas the few-shot technique increased it from 67\% to 79\%. In the few-shot technique, the 10-shot showed 79\% and the 15-shot showed 78\% accuracy score. This suggests that even a small number of labeled examples can help CLIP more effectively recognize the visual differences between healthy and Parkinson’s drawings. Overall, wave drawings showed better results in the zero-shot setting, while spiral drawings showed greater improvement with few-shot learning. These results suggest that few-shot learning can be useful when only a limited number of labeled images are available.

\section{Conclusion}
In this study, we examined the potential of the Contrastive Language–Image Pretraining (CLIP) model to detect Parkinson's disease (PD) from hand-drawn wave and spiral patterns in zero-shot and few-shot settings. The results show CLIP's ability to classify handwriting with Parkinson features without training on large amounts of data. The experimental results demonstrated that the 10-shot setting yielded the highest overall accuracy (73\% and 79\% for wave drawings and spiral drawings, respectively), along with the highest F1-scores, specificity, AUC-ROC, Cohen's Kappa, and Matthews's Correlation Coefficient compared to other Zero-Shot settings. Additionally, the few-shot learning approach significantly reduced misclassification rates. Moreover, statistical significance analysis proved that the few-shot models exhibited highly significant results (p<0.001). This study has several limitations, including a relatively small dataset of only 102 images per drawing type. For this reason, we used zero-shot, one-shot, and few-shot analysis. Also, we used only CLIP ViT-B/32, without fine-tuning, to analyze the results for zero-shot, one-shot, and few-shot learning. However, future studies should use larger datasets, test different CLIP models, and use more reliable sampling methods for few-shot learning.

\bibliographystyle{ieeetr}  
\bibliography{references}

\end{document}